\documentclass[letterpaper, 10 pt, conference]{ieeeconf}

\IEEEoverridecommandlockouts
\usepackage{comment}
\usepackage{graphicx}
\usepackage{amsmath}
\usepackage{amssymb}
\usepackage{booktabs}
\usepackage{subcaption}
\usepackage{array}
\usepackage{makecell}
\usepackage{flushend}
\usepackage{algorithm}
\usepackage{algpseudocode}

\title{\LARGE \bf
Exo-UMI: An In-the-Wild Robot Teaching System with Exoskeleton Tracking and the Action-Conditioned Tactile Expert
}

\author{Pengyu An, Yancong Wei, Yu Zhang, Sicheng Liu, Kangkang Dong, Houde Liu$^{*}$%
\thanks{Pengyu An, Yancong Wei, Yu Zhang, Kangkang Dong, Houde Liu are with Tsinghua Shenzhen International Graduate School, Shenzhen 518055, China.}%
\thanks{Sicheng Liu is with Actibot Intelligence, China.}%
\thanks{$^{*}$Corresponding to liu.hd@sz.tsinghua.edu.cn.}%
}

\begin{document}

\maketitle
\thispagestyle{empty}
\pagestyle{empty}

\begin{abstract}
Portable robot demonstration collection can scale imitation learning efficiently, but appearance-based tracking and vision-only policies remain brittle in contact-rich tasks. We present \textbf{Exo-UMI}, a portable robot teaching system that utilizes robust exoskeleton-based positioning. In a 30~cm workspace, Exo-UMI achieves an average position error of 3.6~mm, comparable to VR tracking at 3.5~mm and substantially lower than T265 visual-inertial tracking at 15.6~mm. For thin and durable piezoresistive tactile sensing, we introduce the Three-Channel Contact Image (\textbf{TCCI}), which assigns fixed semantics to contact magnitude, occupancy, and temporal change. We further introduce the Action-Conditioned Tactile Expert (\textbf{ACTE}) for general-purpose robot policies. A probe-selected action memory predicts the touch implied by a tactile-free plan. The discrepancy between measured and predicted touch then drives bounded corrections to undispatched actions while the semantic planner remains frozen. Across seven data-collection tasks on two robot platforms, Exo-UMI collects 1407 demonstrations in 479 minutes and achieves 80\% mean success. The full ACTE model raises soft-cube stacking success from 65\% to 90\% over the no-tactile baseline. Our tactile pretraining shows a 5\%--10\% success advantage over the compared alternatives.
\end{abstract}

\begin{figure*}[t]
\centering
\includegraphics[width=0.98\linewidth]{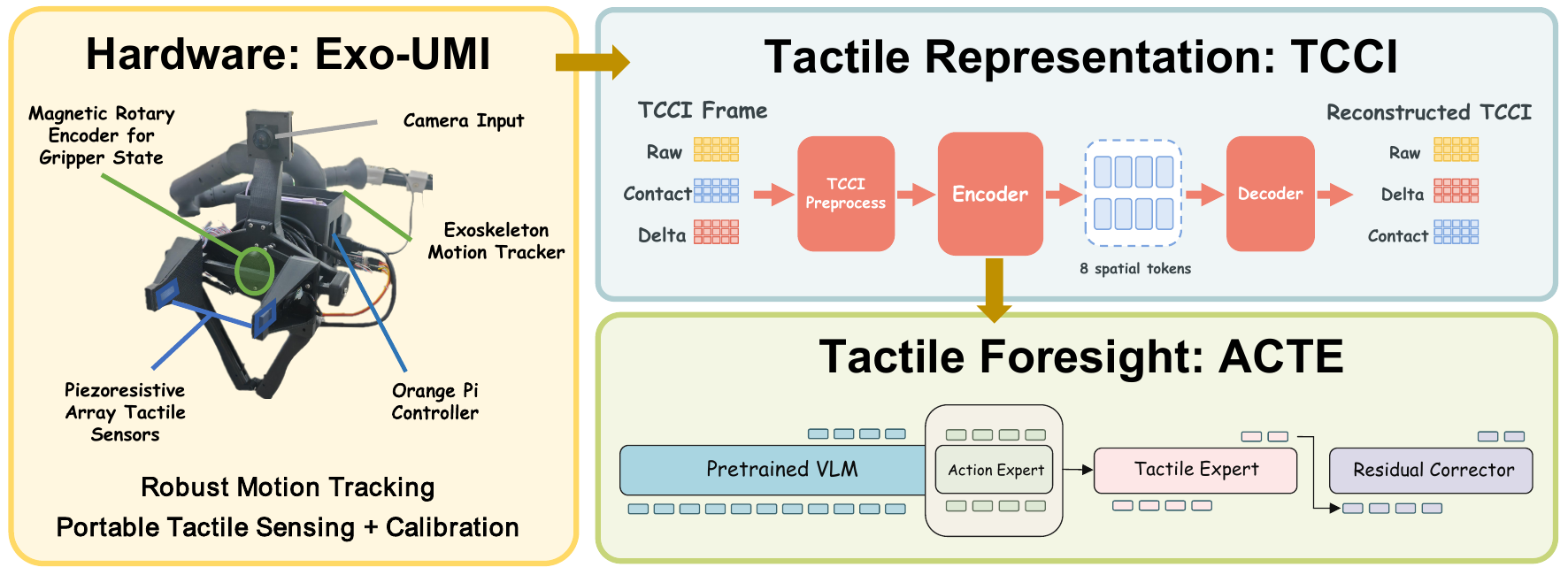}
\caption{
We propose a hardware–algorithm co-design framework for robot learning with tactile foresight. We present \textbf{Exo-UMI}, an exoskeleton-enhanced extension for the UMI~\cite{chi2024universal} system (left). With the hardware, we learn tactile representation by tactile semantic image reconstruction (middle). Besides, we develop a plan-conditioned tactile correction expert and evaluate it on multiple real-world robotic tasks (right).
}
\label{fig:overview}
\end{figure*}

\section{INTRODUCTION}
Robot imitation learning has advanced rapidly with the emergence of stronger policy architectures and larger multimodal datasets, yet data collection remains crucial in embodied manipulation~\cite{xu2025exumi}. Teleoperation with dual-arm or master-slave hardware~\cite{li2023penetration,luo2025human,mandlekar2018roboturk,wu2024wristband,zhu2023viola} can produce high-quality demonstrations, but it is expensive, labor intensive, and difficult to scale. Handheld in-the-wild collection systems such as UMI~\cite{chi2024universal} offer a compelling alternative by decoupling demonstration capture from the target robot embodiment. Nevertheless, current UMI-style systems still exhibit several practical limitations.

\begin{figure}[t]
\centering
\includegraphics[width=\linewidth]{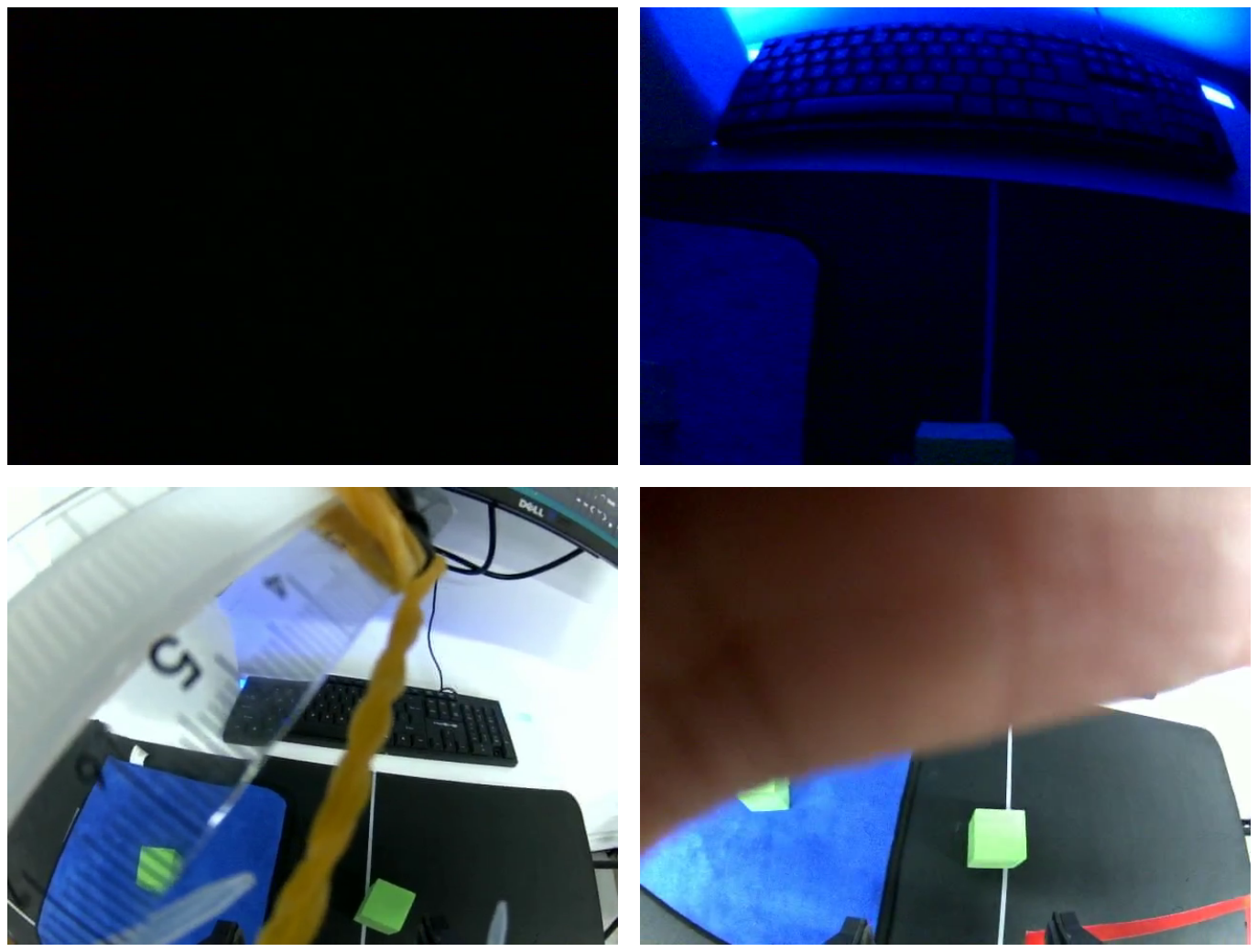}
\caption{Hard scenarios for SLAM (darkness, occlusion, etc.).}
\label{fig:slam_hard_scenarios}
\end{figure}

First, pose acquisition remains fragile: visual SLAM-based UMI systems~\cite{chi2024universal,zhaxizhuoma2025fastumi,liu2025vitamin,zhutouch,liu2025forcemimic,seo2025legato} require textured scenes and are challenged by darkness and occlusion (Fig.~\ref{fig:slam_hard_scenarios}); VR ~\cite{xu2025exumi} requires prolonged headset wear and can lose controller accuracy outside the tracked view; and optical motion capture and HTC Vive require prepared infrastructure~\cite{wu2025freetacman}. Second, cameras, tactile sensors, proprioception, and gripper-width streams have different rates and delays, making temporal alignment necessary~\cite{chi2024universal,xu2025exumi}. Third, tactile sensing is still under-exploited in portable teaching systems, and common per-frame heatmaps provide unstable semantics for policy learning~\cite{liu2025vitamin,niu2026learning,zhutouch}.

We present \textbf{Exo-UMI}, an \underline{\textbf{exo}}skeleton-combined \underline{\textbf{UMI}} system synchronizing kinematic tracking, vision, gripper width, and fingertip touch. Its pipeline covers calibration, latency estimation, temporal alignment, and deployment. Our \underline{\textbf{T}}hree-\underline{\textbf{C}}hannel \underline{\textbf{C}}ontact \underline{\textbf{I}}mage (\textbf{TCCI}) gives array measurements fixed, interpretable semantics.

At the policy level, a general-purpose policy such as $\pi_{0.5}$~\cite{physicalintelligence2025pi05} predicts a tactile-free action chunk. Our \underline{\textbf{A}}ction-\underline{\textbf{C}}onditioned \underline{\textbf{T}}actile \underline{\textbf{E}}xpert (\textbf{ACTE}) predicts the expected touch, compares it with measured contact, and corrects only undispatched actions.

The contributions of this paper are threefold:
\begin{enumerate}
\item A portable teaching system integrating established exoskeleton tracking with thin fingertip sensing, synchronized multimodal collection, and calibrated cross-embodiment deployment.
\item A compact representation with fixed magnitude, occupancy, and temporal-change magnitude channels, integrated into our proposed algorithm for contact-rich manipulation.
\item A two-stage tactile pathway combining plan-conditioned expected-touch prediction with bounded correction of undispatched actions around a frozen base policy; its corrector uses measured touch and the measured--expected discrepancy.
\end{enumerate}

\section{RELATED WORK}
\subsection{In-the-wild Robot Teaching System}
Portable robot teaching systems collect demonstrations without the target robot. UMI established this paradigm with visual SLAM and cross-embodiment transfer~\cite{chi2024universal}, but SLAM-based variants such as FastUMI~\cite{zhaxizhuoma2025fastumi}, ViTaMIn~\cite{liu2025vitamin}, and Touch in the Wild~\cite{zhutouch} depend on scene texture. VR-based exUMI requires headset wear and controller visibility~\cite{xu2025exumi}, while optical motion capture and HTC Vive require calibrated external infrastructure~\cite{wu2025freetacman}. Kinematic exoskeletons instead provide scene-independent joint tracking~\cite{yang2024ace}: AirExo enables portable dual-arm teleoperation and in-the-wild collection, AirExo-2 scales collection through pseudo-robot data adaptation, HOMIE combines isomorphic arms, gloves, and a pedal for humanoid loco-manipulation, and UME adds haptic torque feedback and cross-robot retargeting for compliant policies~\cite{fang2023airexo,fang2025airexo,ben2025homie,liang2026ume}. Whereas these works establish kinematic teaching and retargeting, Exo-UMI integrates thin tactile arrays with synchronized wrist vision, pose, and gripper streams, then reuses calibration and timing conventions for tactile-policy deployment.

\subsection{Tactile Sensing and Representation}
Tactile sensing aids contact-rich manipulation when vision is ambiguous~\cite{huang20253d,liu2025vitamin,xu2025exumi,zhutouch}. Vision-based sensors provide dense geometry but add size, fragility, and mechanical complexity~\cite{lambeta2020digit,lin2023dtact,lin20239dtact,yuan2017gelsight}; thin piezoresistive arrays integrate more easily but yield sparse, low-resolution signals. Prior representations include raw values, point clouds, visual tokens, and pretrained features~\cite{cheng2025omnivtla,su2024sim2real,suresh2024neuralfeels,yin2023rotating,yu2025mimictouch,yuan2024robot}. TCCI assigns explicit magnitude, occupancy, and change channels, whereas pseudocolor heatmaps~\cite{huang20253d,niu2026learning,zhutouch} primarily encode magnitude through color.

\subsection{Tactile Feedback for Visuomotor Policies}
Visuotactile policies fuse touch with vision for contact-rich and in-hand manipulation~\cite{su2024sim2real,yin2023rotating,yuan2024robot,liu2025vitamin,yu2025mimictouch}, with extensions including tactile-language-action alignment, 3D observation, touch prediction, and slow--fast control~\cite{cheng2025omnivtla,zhang2026vtla,huang20253d,niu2026learning,xue2025reactive}. Rather than couple planning and correction through measured touch, we retain a tactile-free VLA planner, predict expected contact, and apply bounded residuals from measured--expected discrepancies.

\section{EXO-UMI SYSTEM}
\subsection{Hardware Design}
\begin{figure*}[t]
\centering
\begin{subfigure}[b]{0.61\textwidth}
    \centering
    \includegraphics[width=\linewidth]{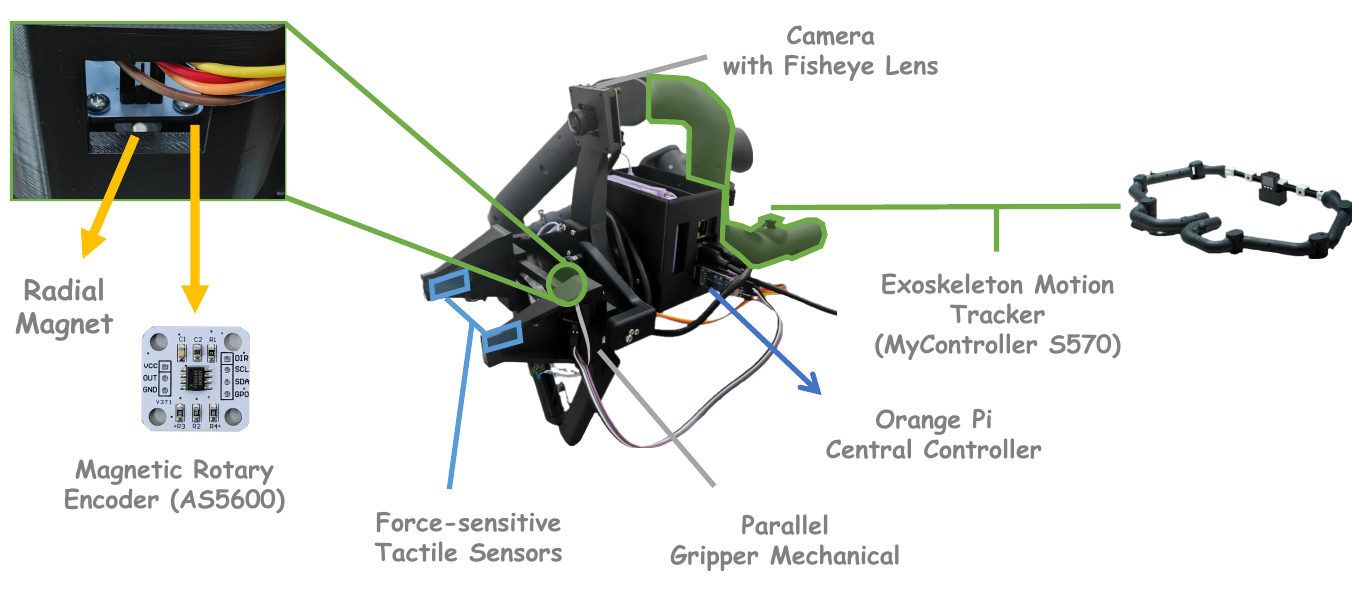}
    \caption{}
\end{subfigure}
\hspace{0.06\textwidth}
\begin{subfigure}[b]{0.24\textwidth}
    \centering
    \includegraphics[width=\linewidth]{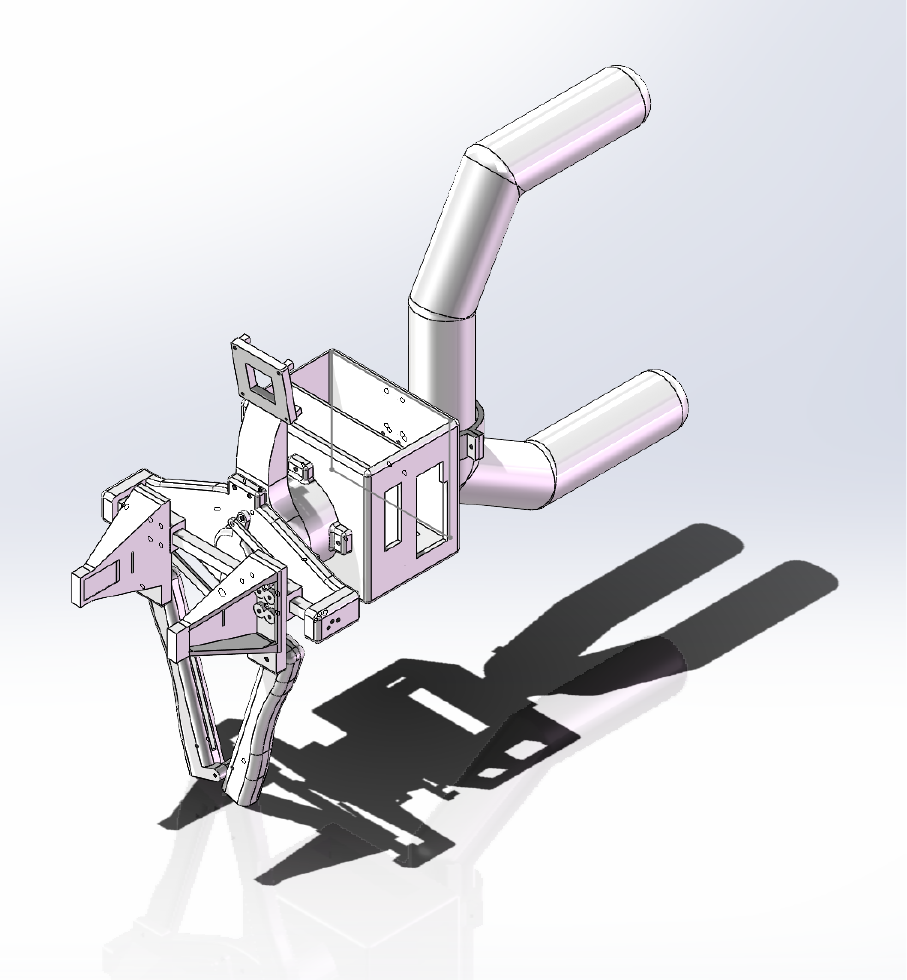}
    \caption{}
\end{subfigure}
\caption{Exo-UMI \textbf{hardware} system. (a) The system integrates exoskeleton motion capture with two fingertip piezoresistive tactile sensors. (b) The assembled portable Exo-UMI device. A central controller supports synchronized collection; calibrated mounting transforms and platform-specific inverse kinematics support robot deployment.}
\label{fig:hardware}
\end{figure*}

The device in Fig.~\ref{fig:hardware} combines scene-independent kinematics, common-clock multimodal recording, and calibrated relative-action deployment.

\textbf{Exoskeleton Motion Tracker.} Unlike visual or headset tracking, Exo-UMI computes the 6-DoF endpoint pose by forward kinematics from the magnetic joint encoders of an Elephant Robotics MyController S570. This scene-independent mechanism covers the reachable workspace without camera line of sight or external base stations and follows prior cross-platform exoskeleton tracking~\cite{yang2024ace}.

\textbf{Magnetic Rotary Encoder.} A coaxial AS5600 encoder measures gripper angle~\cite{xu2025exumi}; calibrated interpolation converts it to jaw width.

\textbf{Fingertip Piezoresistive Sensors.} Each fingertip carries a silicone-covered $5\times6$ piezoresistive array thinner than 0.4~mm~\cite{huang20253d}. Its low profile preserves gripper geometry, while silicone protects the array and improves contact on irregular objects.

\textbf{Visual Input.} A wrist-mounted fisheye camera captures a 140$^\circ$ field of view at 30~Hz. Following UMI~\cite{chi2024universal}, its fixed fingertip-relative pose reduces the visual gap between collection and deployment.

\textbf{Onboard Control and Integration.} A D-Robotics RDK X5 single-board computer (or Orange Pi) acquires camera frames, exoskeleton states, gripper angle, and two tactile arrays on a common host clock. It records timestamped streams and supports additional sensors without a separate logging computer.

\textbf{Cost and Accessibility.} The prototype costs approximately CNY~12.3k, dominated by the commercial exoskeleton; the remaining sensing and computing modules use compact, readily available components.



\subsection{Automated Calibration and Temporal Alignment}



Exo-UMI uses three lightweight calibration procedures. First, discrete reference measurements and linear interpolation map AS5600 encoder angles to physical gripper widths. Second, we calibrate a fixed transform chain from the raw exoskeleton endpoint to the actual TCP of the handheld gripper, compensating angular zero-point bias and the fixed structural offset. As summarized in Algorithm~\ref{alg:pose_calibration}, four neutral-orientation configurations each contribute five raw RPY samples; nested circular means estimate the angular zero offset without discontinuities at $\pm\pi$:
\begin{equation}
\begin{aligned}
{}^{\mathrm{exo}}\mathbf{T}_{\mathrm{tcp}}
&= {}^{\mathrm{exo}}\mathbf{T}_{\mathrm{\tilde{eef}}}
   \, {}^{\mathrm{\tilde{eef}}}\mathbf{T}_{\mathrm{eef}}
   \, {}^{\mathrm{eef}}\mathbf{T}_{\mathrm{tcp}} \\
&= {}^{\mathrm{exo}}\mathbf{T}_{\tilde{\mathrm{eef}}}
\left({}^{\mathrm{eef}}\mathbf{T}_{\tilde{\mathrm{eef}}}\right)^{-1}
{}^{\mathrm{eef}}\mathbf{T}_{\mathrm{tcp}},
\end{aligned}
\label{eq:pose_map}
\end{equation}
where ${}^{\mathrm{exo}}\mathbf{T}_{\mathrm{tcp}}$ denotes the TCP pose expressed in the exoskeleton frame, $\tilde{\mathrm{eef}}$ is the raw endpoint frame, and $\mathrm{eef}$ is the zero-corrected endpoint frame. Policy actions are expressed relative to the TCP at the observation anchoring each action chunk, which reduces sensitivity to global frame placement and supports embodiment transfer~\cite{chi2024universal,xu2025exumi,liu2026rdt2}.

For deployment, a fixed mounting transform maps poses from the teaching frame $M$ to a target robot base frame $B$:
\begin{equation}
{}^{B}\mathbf T_{\mathrm{tcp}}
={}^B\mathbf T_M\,{}^M\mathbf T_{\mathrm{tcp}},
{}^B\mathbf p_{\mathrm{tcp}}
={}^B\mathbf R_M\,{}^M\mathbf p_{\mathrm{tcp}}+{}^B\mathbf t_M .
\label{eq:mount_transform}
\end{equation}
The same rigid transform is applied to translation and orientation before inverse kinematics. Workspace limits are therefore checked in metric base-frame coordinates rather than normalized policy coordinates.

\begin{algorithm}[t]
\caption{Exoskeleton Pose Calibration and Cross-Embodiment Encoding}
\label{alg:pose_calibration}
\footnotesize
\begin{algorithmic}[1]
\Require RPY samples $\{\boldsymbol\theta_{k,s}\}_{k=1,s=1}^{K,S}$; raw endpoint poses $\{\boldsymbol\xi_t\}_{t=0}^{T-1}$; fixed TCP offset ${}^{E}\mathbf T_C$; mounting transform ${}^{B}\mathbf T_M$; reference index $u$
\Ensure Robot-base TCP poses $\{{}^{B}\mathbf T_{C,t}\}$ and relative pose codes $\{\mathbf a_t^{\mathrm{pose}}\}$
\For{$k=1,\ldots,K$ and $c\in\{r,p,y\}$}
    \State $\bar\theta_{k,c}\gets\operatorname{atan2}\!\left(\sum_s\sin\theta_{k,s,c},\sum_s\cos\theta_{k,s,c}\right)$
\EndFor
\For{$c\in\{r,p,y\}$}
    \State $\theta^0_c\gets\operatorname{atan2}\!\left(\sum_k\sin\bar\theta_{k,c},\sum_k\cos\bar\theta_{k,c}\right)$
\EndFor
\State ${}^{\tilde E}\mathbf T_E\gets\mathrm{SE3}(\mathbf 0,\boldsymbol\theta^0)^{-1}$ \Comment{remove angular zero offset}
\For{$t=0,\ldots,T-1$}
    \State ${}^{M}\mathbf T_{\tilde E,t}\gets\mathrm{SE3}(\boldsymbol\xi_t)$
    \State ${}^{M}\mathbf T_{C,t}\gets{}^{M}\mathbf T_{\tilde E,t}\,{}^{\tilde E}\mathbf T_E\,{}^{E}\mathbf T_C$
    \State ${}^{B}\mathbf T_{C,t}\gets{}^{B}\mathbf T_M\,{}^{M}\mathbf T_{C,t}$
\EndFor
\For{$t=0,\ldots,T-1$}
    \State $\Delta\mathbf T_t\gets({}^{B}\mathbf T_{C,u})^{-1}{}^{B}\mathbf T_{C,t}$
    \State $\mathbf r_t^{6}\gets\operatorname{vec}_{\mathrm{row}}(\Delta\mathbf R_t[1\!:\!2,:])$
    \State $\mathbf a_t^{\mathrm{pose}}\gets[\Delta\mathbf p_t,\mathbf r_t^{6}]$
\EndFor
\State \Return $\{{}^{B}\mathbf T_{C,t}\},\{\mathbf a_t^{\mathrm{pose}}\}$
\end{algorithmic}
\end{algorithm}

In Algorithm~\ref{alg:pose_calibration}, $K=4$ configurations each provide $S=5$ RPY samples; circular means estimate angular bias. $\mathrm{SE3}$ converts translation and XYZ Euler angles to transforms. Frames $M,B,\tilde E,E,C$ denote teaching, robot base, raw endpoint, corrected endpoint, and TCP. The reference is $u=0$ for trajectory encoding and the current observation for policy chunks; deployment composes decoded relative poses with that same TCP reference. Translation and two rotation rows form nine pose dimensions, with jaw width as the tenth action dimension. Rotation decoding orthogonalizes the rows and constructs the third by their cross product.

Third, we measure camera and robot latency and propagate both estimates through data conversion and deployment. Robot latency is estimated by aligning commanded sinusoidal motions with measured TCP trajectories.

Common-clock recording feeds a replay buffer of aligned RGB, TCCI, states, and future actions; conversion interpolates TCP pose and gripper width. Deployment reuses these timing and action conventions, applies the target platform's mounting transform and inverse kinematics, and preserves dispatched commands. PiPER and NERO deployment demonstrates a shared data interface with platform-specific adaptation, not zero-adaptation policy transfer.

\section{ACTE: ACTION-PLAN-CONDITIONED TACTILE WORLD EXPERT}
\subsection{General-purpose VLA Backbone and Two-Stage Learning}
We add tactile correction between plan updates while preserving semantic planning. The tactile-free base uses StarVLA~\cite{community2026starvla} and OpenPI-compatible $\pi_{0.5}$~\cite{physicalintelligence2025pi05}: a PaliGemma VLM and flow-matching Action Expert initialized from a converted bfloat16 checkpoint. Given wrist images $\mathbf I_t$, language instruction $l$, and proprioceptive state $\mathbf s_t$, this base policy produces an action chunk together with internal Action Expert features,
\begin{equation}
(\widehat{\mathbf A}_t,\mathbf H_A)=
\pi_{0.5}(\mathbf I_t,l,\mathbf s_t),\qquad
\widehat{\mathbf A}_t\in\mathbb R^{H\times d_a}.
\label{eq:base_policy}
\end{equation}
We use $H=50$ and $d_a=32$ to preserve checkpoint compatibility. The first ten dimensions encode valid Exo-UMI actions---relative translation (3), a row-major 6D rotation representation (6), and gripper width (1)---while the remaining 22 dimensions are zero-padded and masked from the loss.

Stage~1 excludes touch, adapting the VLM with rank-16 LoRA and fully fine-tuning the Action Expert and its projections. Stage~2 freezes the base policy and trains only the tactile pathway and memory bridges. Plan-conditioned foresight and measured touch drive residual corrections, while contact-aware sampling and an active-chunk cache support learning and deployment.

\begin{figure*}[t]
\centering
\includegraphics[width=0.98\linewidth]{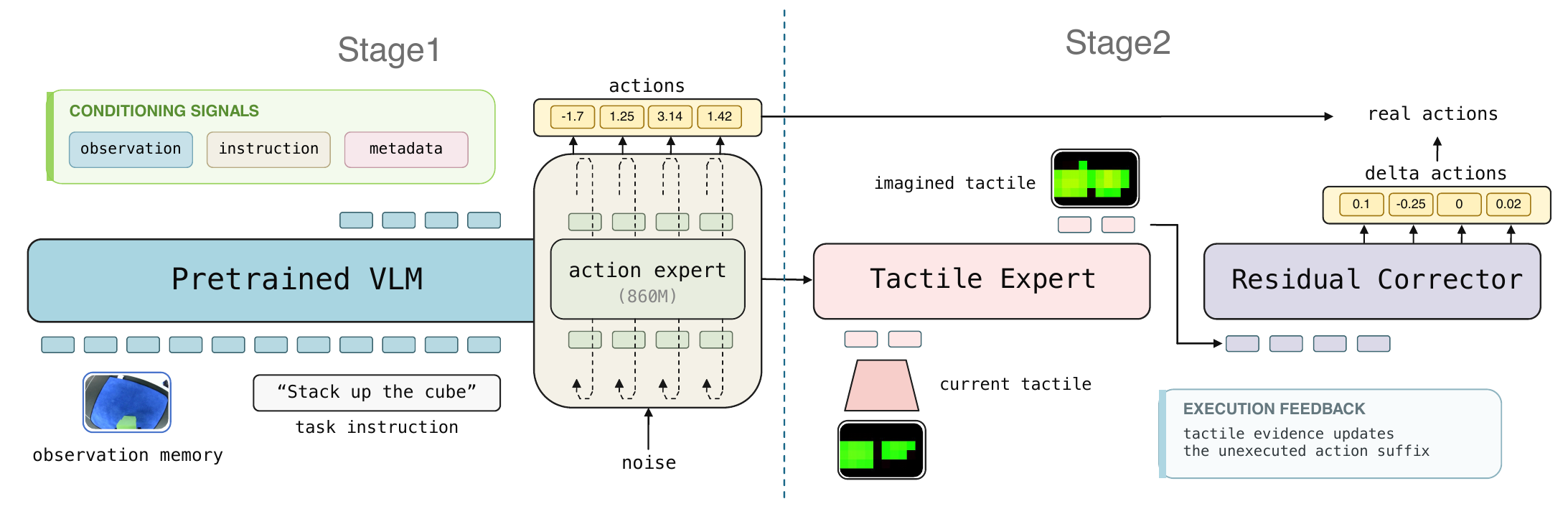}
\caption{Two-stage policy. The blue VLM and pale-gray Action Expert are frozen in Stage~2; the pink tactile pathway and lavender residual corrector are trained. Plan-conditioned foresight excludes measured touch; the measured tactile encoding conditions residual correction.}
\label{fig:pipeline}
\end{figure*}

\subsection{Action Plan Memory by Layer Probing}
Action memory supplies plan context beyond numeric actions. We probe candidate hidden states $\mathbf H_A^{(\ell)}$ by predicting pooled tactile latents for the current and next eight steps, with the base policy and tactile target encoder frozen. We select
\begin{equation}
\ell^*=\arg\min_{\ell\in\mathcal L}
\mathcal L_{\mathrm{probe}}^{(\ell)},\qquad
\mathbf C_A=B_A(\mathbf H_A^{(\ell^*)}),
\label{eq:probe}
\end{equation}
where $B_A$ projects 1024-dimensional hidden states to 256-dimensional tactile embeddings. Candidates $\{4,6,8,11,13,15,17\}$ use zero-based indices after the shared input layer. The lowest held-out tactile-prediction MSE determines the layer, fixed before Stage~2.

\subsection{TCCI-Guided Tactile Representation Learning}
Per-frame-normalized tactile heatmaps~\cite{huang20253d} obscure intensity consistency over time. TCCI uses fixed magnitude, occupancy, and change semantics; our comparison heatmaps also use a fixed scale.

Let $F_t$ denote baseline-corrected sensor readings. After suppressing readings below a 100-count deadband, we use a fixed 2000-count scale and temporal filtering to obtain magnitude $r_t\in[0,1]$. The occupancy threshold is $\tau=0.05$; scales are shared across frames rather than normalized per frame. The three TCCI channels and their assembled image are
\begin{equation}
\begin{aligned}
\mathbf C_{1,t} &= r_t,\\
\mathbf C_{2,t} &= \mathbb 1(r_t>\tau),\\
\mathbf C_{3,t} &= \mathrm{clip}(|r_t-r_{t-1}|,0,1),\\
\mathbf X_t &= \operatorname{concat}
\bigl(\mathbf C_{1,t},\mathbf C_{2,t},\mathbf C_{3,t}\bigr).
\end{aligned}
\label{eq:tcci}
\end{equation}
The channels describe relative sensor magnitude, binary contact topology, and temporal-change magnitude, respectively. Change highlights onset, redistribution, and release, but neither its direction nor slip uniquely.

\begin{figure*}[t]
\centering
\begin{subfigure}[b]{0.18\linewidth}
    \includegraphics[width=\linewidth]{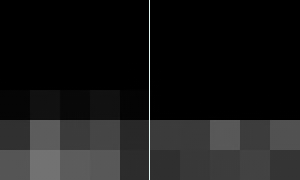}
    \caption{Magnitude}
\end{subfigure}\hspace{0.015\linewidth}
\begin{subfigure}[b]{0.18\linewidth}
    \includegraphics[width=\linewidth]{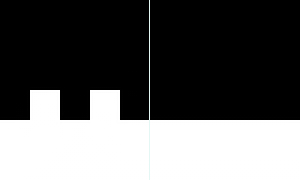}
    \caption{Contact mask}
\end{subfigure}\hspace{0.015\linewidth}
\begin{subfigure}[b]{0.18\linewidth}
    \includegraphics[width=\linewidth]{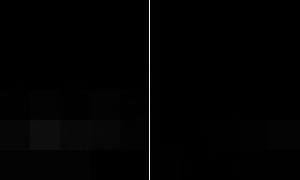}
    \caption{Temporal change}
\end{subfigure}\hspace{0.015\linewidth}
\begin{subfigure}[b]{0.18\linewidth}
    \includegraphics[width=\linewidth]{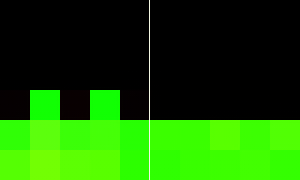}
    \caption{TCCI}
\end{subfigure}
\caption{TCCI encodes fixed-scale contact magnitude, binary occupancy, and inter-frame change before spatial tokenization.}
\label{fig:tcci}
\end{figure*}

Oriented fingertip arrays form a $6\times10$ grid, upsampled to a $180\times300$ \texttt{uint8} image in $[\mathbf C_1,\mathbf C_2,\mathbf C_3]$ order (Fig.~\ref{fig:tcci}), with bytes $\operatorname{round}(255\mathbf C_i)$. Loading area-resamples to taxels, divides by 255, thresholds occupancy at 0.5, and reorders to $[\mathbf C_1,\mathbf C_3,\mathbf C_2]$. A three-layer encoder produces $\mathbf Z_t=E_T(\mathbf X_t)\in\mathbb R^{8\times256}$ on a $2\times4$ token grid. Reconstruction pretraining uses smooth-$L_1$ for magnitude/change and binary cross-entropy for occupancy; Stage~2 jointly optimizes the encoder.

\subsection{Tactile Foresight and Residual Correction}
Action Plan Memory supplies plan context; foresight converts this context, the action sequence, and execution offsets into an expected-contact reference without measured touch,
\begin{equation}
\widehat{\mathbf Z}_{t:t+H-1}
=F_\theta(\mathbf C_A,\widetilde{\mathbf A}_t,\mathbf o,\mathbf q),
\label{eq:foresight}
\end{equation}
where $\mathbf o$ identifies the sampled execution offset and $\mathbf q$ distinguishes elapsed from correctable actions. During training, for offset $m$, teacher forcing is restricted to the elapsed prefix,
\begin{equation}
\widetilde{\mathbf A}_{t,j}=
\begin{cases}
\mathbf A_{t,j}^{*},&j<m,\\
\widehat{\mathbf A}_{t,j},&j\ge m.
\end{cases}
\label{eq:mixed_plan}
\end{equation}
Current touch $\mathbf Z_{t+m}$ supplies the observed contact state. A transformer decoder combines it with predicted touch, plan context, and $\mathbf D_{t+m}=\mathbf Z_{t+m}-\widehat{\mathbf Z}_{t+m}$, the same-token discrepancy at the selected offset. These inputs motivate plan-aware feedback; their individual causal contributions are not established by the present ablations. The decoder corrects only the mutable suffix,
\begin{equation}
\mathbf A^{\mathrm{exec}}_{t,j}=
\begin{cases}
\mathbf A^{\mathrm{active}}_{t,j},&j<m_{\mathrm{safe}},\\
\mathrm{clip}(\widehat{\mathbf A}_{t,j}+\Delta\mathbf A_{t,j}),&j\ge m_{\mathrm{safe}},
\end{cases}
\label{eq:residual}
\end{equation}
Here $\mathbf A^{\mathrm{active}}$ preserves submitted commands, including earlier corrections. The first mutable index is $m_{\mathrm{safe}}=\max(m,m_{\mathrm{executed}},m_{\mathrm{inflight}})$, using exclusive endpoints and a latency-adjusted offset. Residuals satisfy $\lVert\Delta\mathbf A\rVert_\infty\le0.25$ on the ten valid normalized dimensions; padded residuals remain zero. Valid actions are clipped to $[-1,1]$. The zero-initialized head starts from base behavior, and updates reference the original chunk without accumulating corrections.

Accurate Stage~1 plans can make the natural residual target nearly zero. We therefore perturb the correctable suffix of 70\% of Stage~2 samples with smooth, structured noise. Translation and gripper noise have normalized standard deviations of 0.025 and 0.08, respectively, while rotation noise has a standard deviation of $2^\circ$ and is composed on $\mathrm{SO}(3)$ before conversion back to 6D. Translation, gripper, and rotation noise are capped at 0.075, 0.20, and $6^\circ$, respectively. Because counterfactual tactile labels are unavailable for perturbed actions, foresight is supervised using the unperturbed plan; only the residual corrector and its action target use the perturbed plan. This teaches recovery from synthetic plan errors, not physical contact disturbances. Deployment uses generated plans without injected noise.

\subsection{Contact-Aware Stage-2 Objective}
Contact transitions are sparse, so each plan contributes four offsets. The sampling distribution combines a 30\% uniform component with a 70\% phase-aware component over free motion, contact onset, sustained contact, release, and high-change phases, using phase weights $[1,5,2,3,5]$. The uniform component retains coverage of low-contact intervals. The Stage~2 objective is
\begin{equation}
\begin{split}
\mathcal L={}&\mathcal L_{\mathrm{act}}+0.1\mathcal L_{\mathrm{cur}}
+0.2\mathcal L_{\mathrm{future}}+0.1\mathcal L_{\cos}\\
&+0.005\lVert\Delta\mathbf A\rVert_2^2
+0.1\mathcal L_{\mathrm{recon}},
\end{split}
\label{eq:stage2_loss}
\end{equation}
Here $\mathcal L_{\mathrm{act}}$ covers valid suffix actions; $\mathcal L_{\mathrm{cur}}$, $\mathcal L_{\mathrm{future}}$, and $\mathcal L_{\cos}$ supervise current and next-eight-step tactile latents; reconstruction regularizes the encoder. Targets are detached within each update, while measured latents receive correction gradients. Deployment replaces the teacher-forced training prefix with the original generated plan. Expected touch and Action Plan Memory are cached at offset zero; updates index this reference and run only $E_T$ and the residual decoder. This avoids rerunning the planner or foresight at each correction; actual loop frequency is not reported here.

\section{EXPERIMENTS}

\subsection{Tasks, Data, and Implementation}
\begin{figure*}[t]
\centering
\begin{subfigure}[t]{0.32\textwidth}\centering
\includegraphics[width=\linewidth,keepaspectratio]{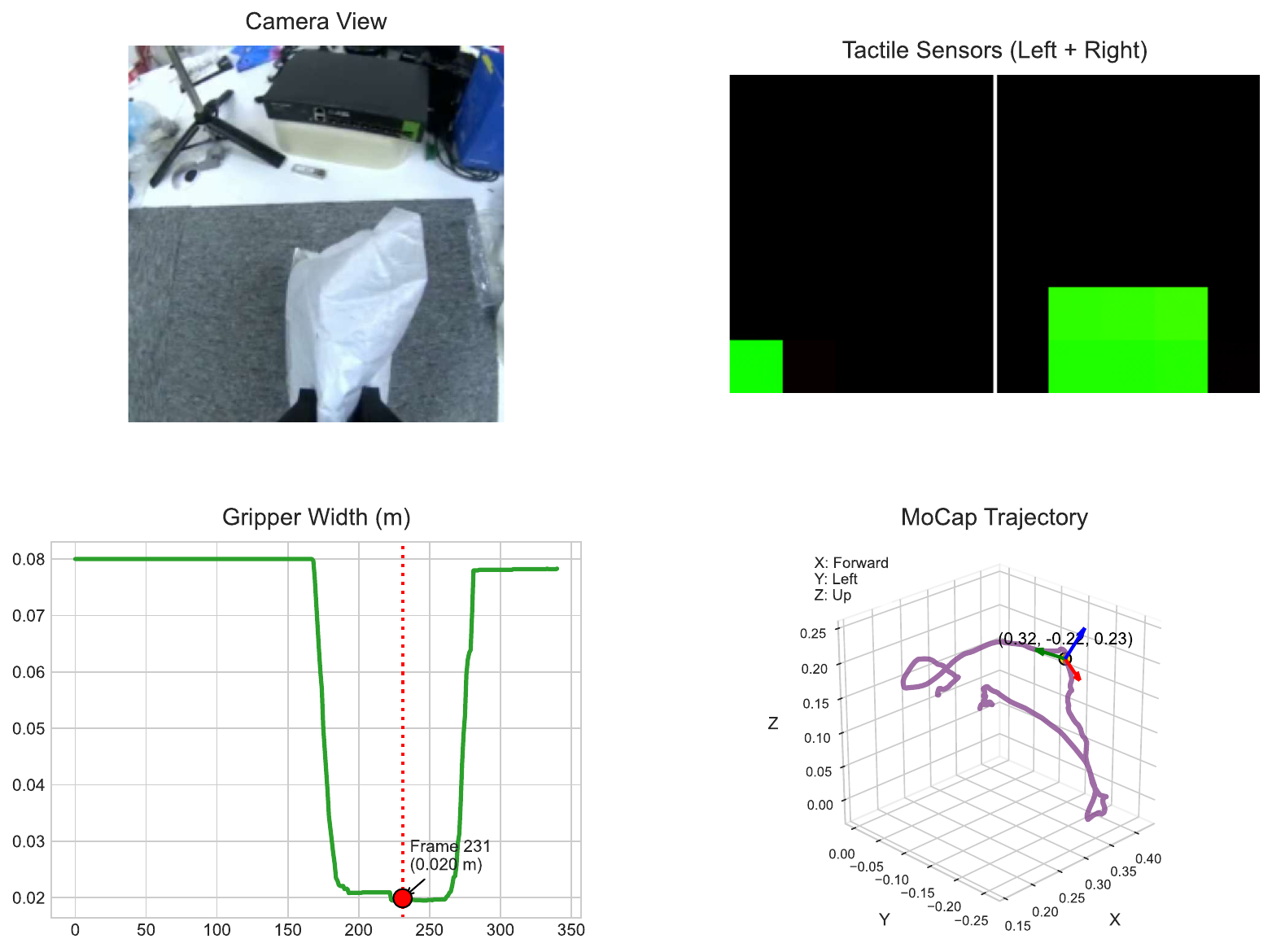}
\caption{Reverse parcel}
\end{subfigure}\hfill
\begin{subfigure}[t]{0.32\textwidth}\centering
\includegraphics[width=\linewidth,keepaspectratio]{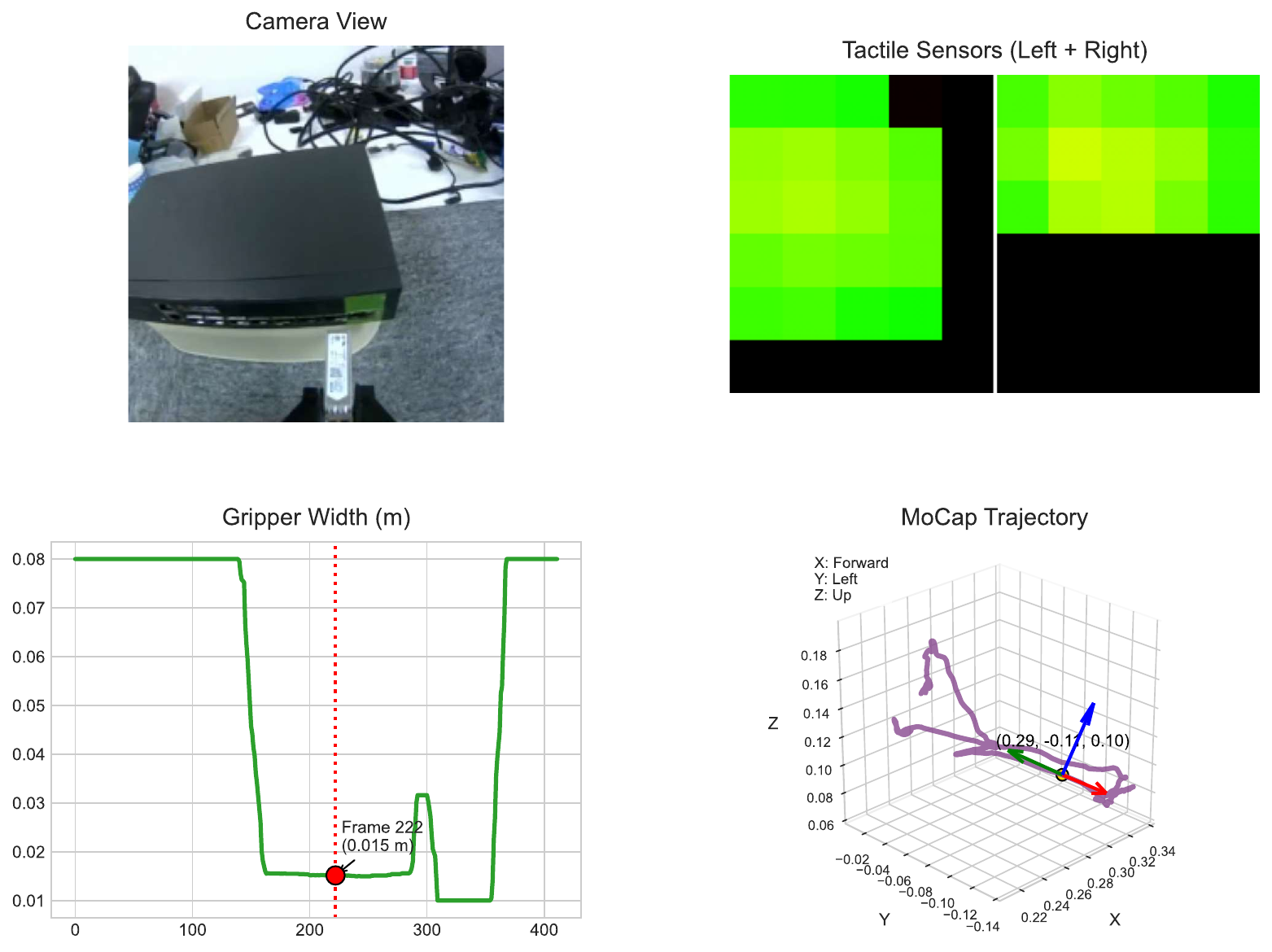}
\caption{Insert optical module}
\end{subfigure}\hfill
\begin{subfigure}[t]{0.32\textwidth}\centering
\includegraphics[width=\linewidth,keepaspectratio]{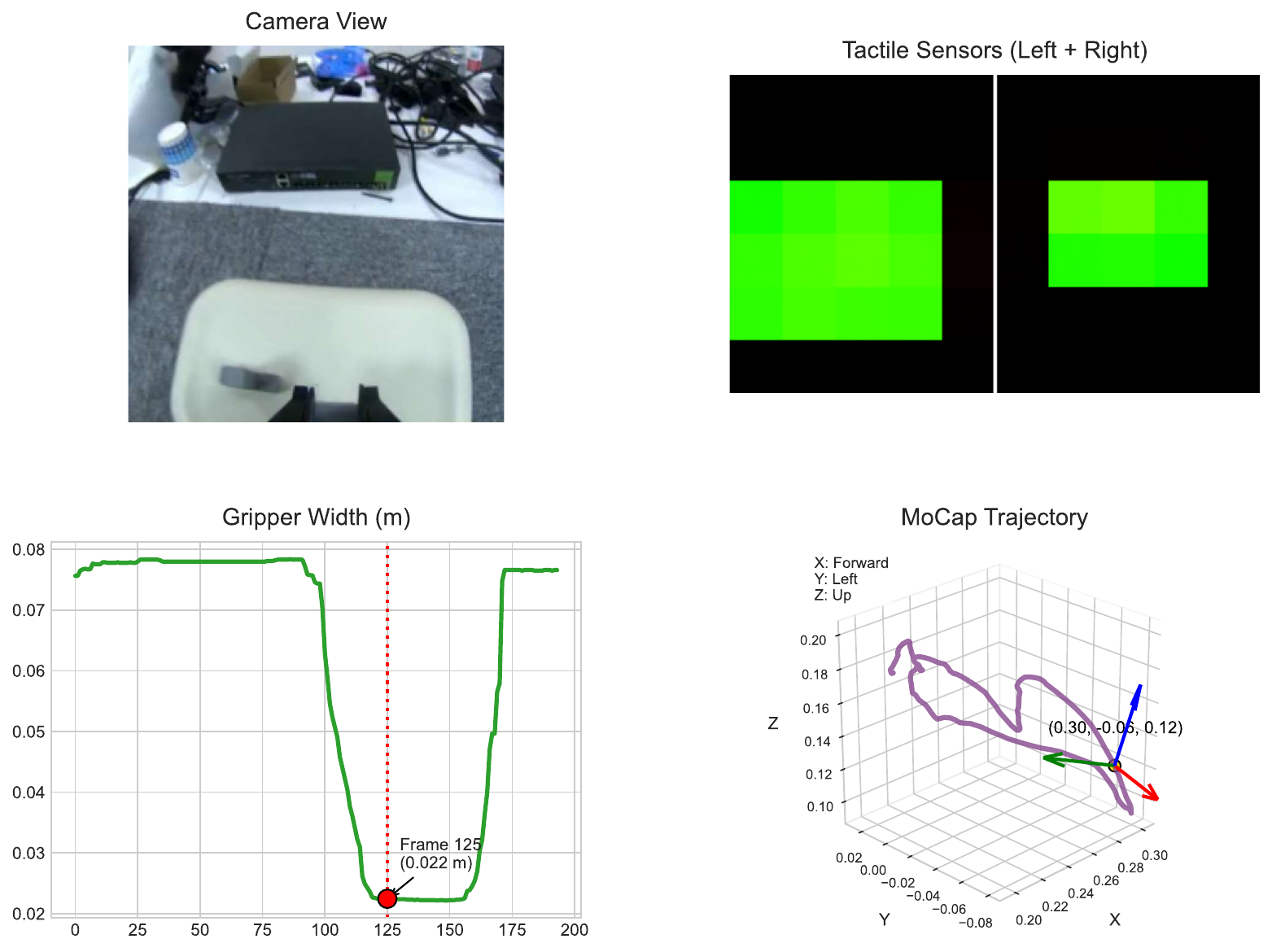}
\caption{Stack hard cubes}
\end{subfigure}\par\vspace{3pt}
\begin{subfigure}[t]{0.32\textwidth}\centering
\includegraphics[width=\linewidth,keepaspectratio]{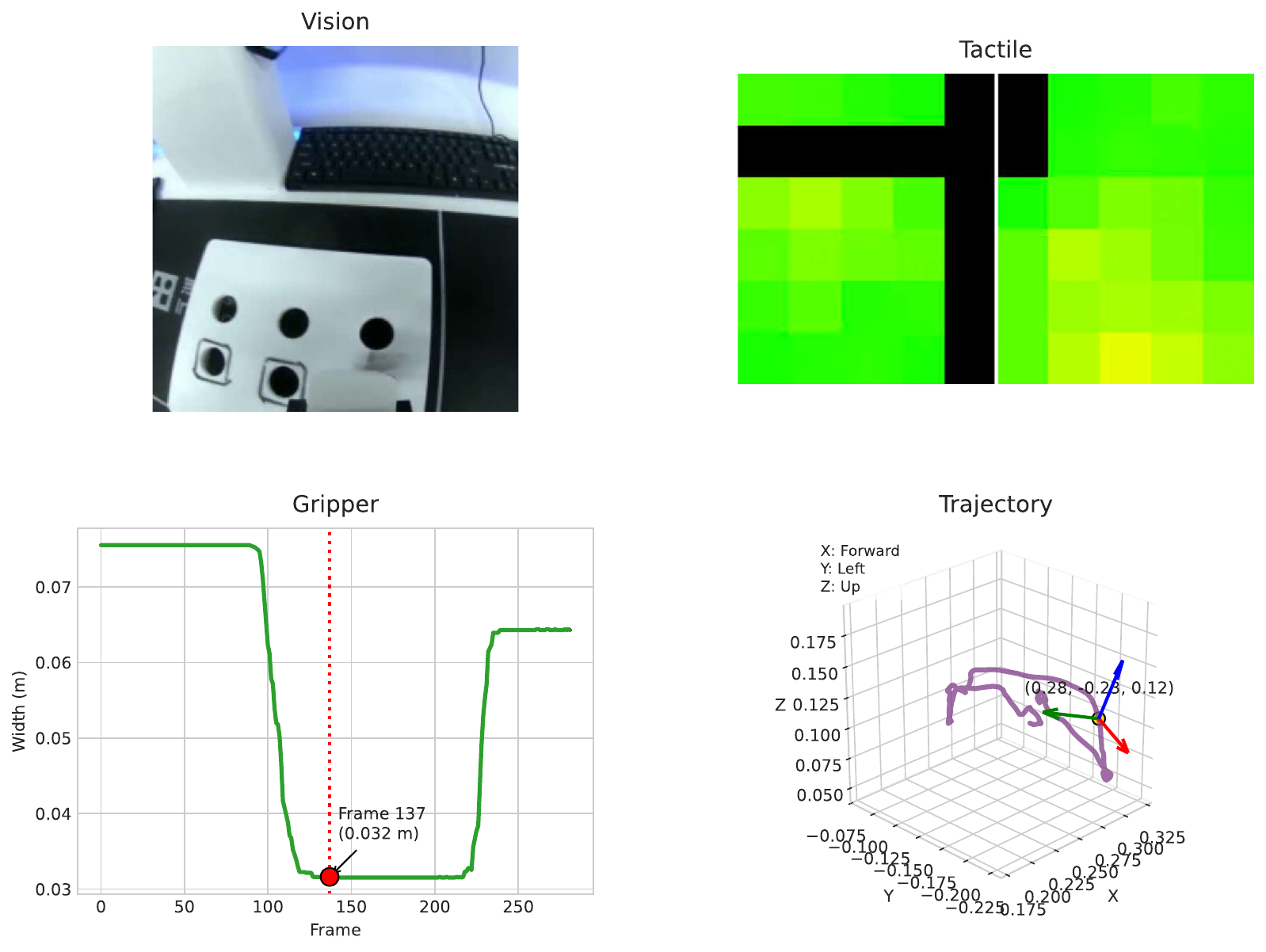}
\caption{Plug in module}
\end{subfigure}\hfill
\begin{subfigure}[t]{0.32\textwidth}\centering
\includegraphics[width=\linewidth,keepaspectratio]{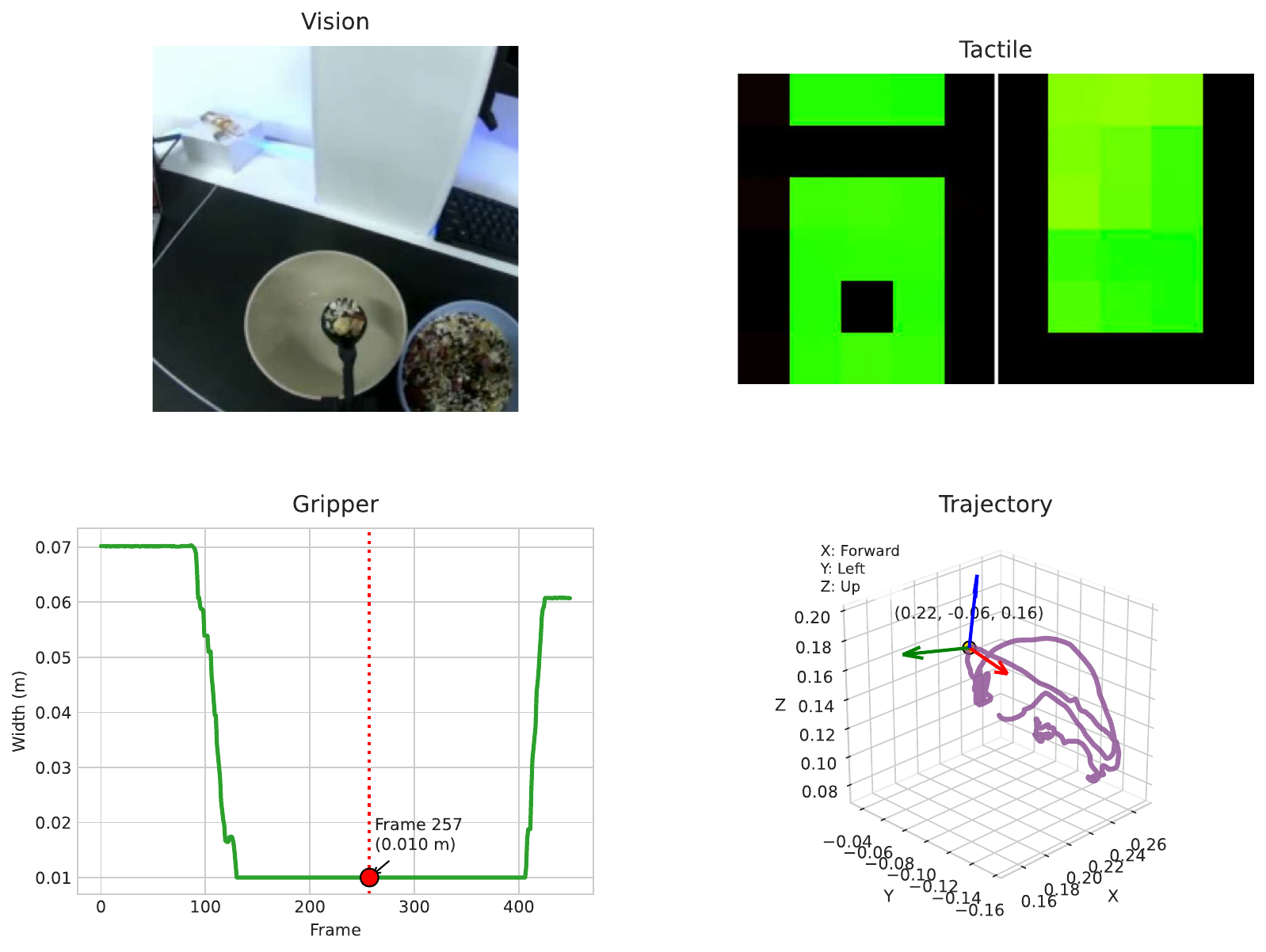}
\caption{Scoop food}
\end{subfigure}\hfill
\begin{subfigure}[t]{0.32\textwidth}\centering
\includegraphics[width=\linewidth,keepaspectratio]{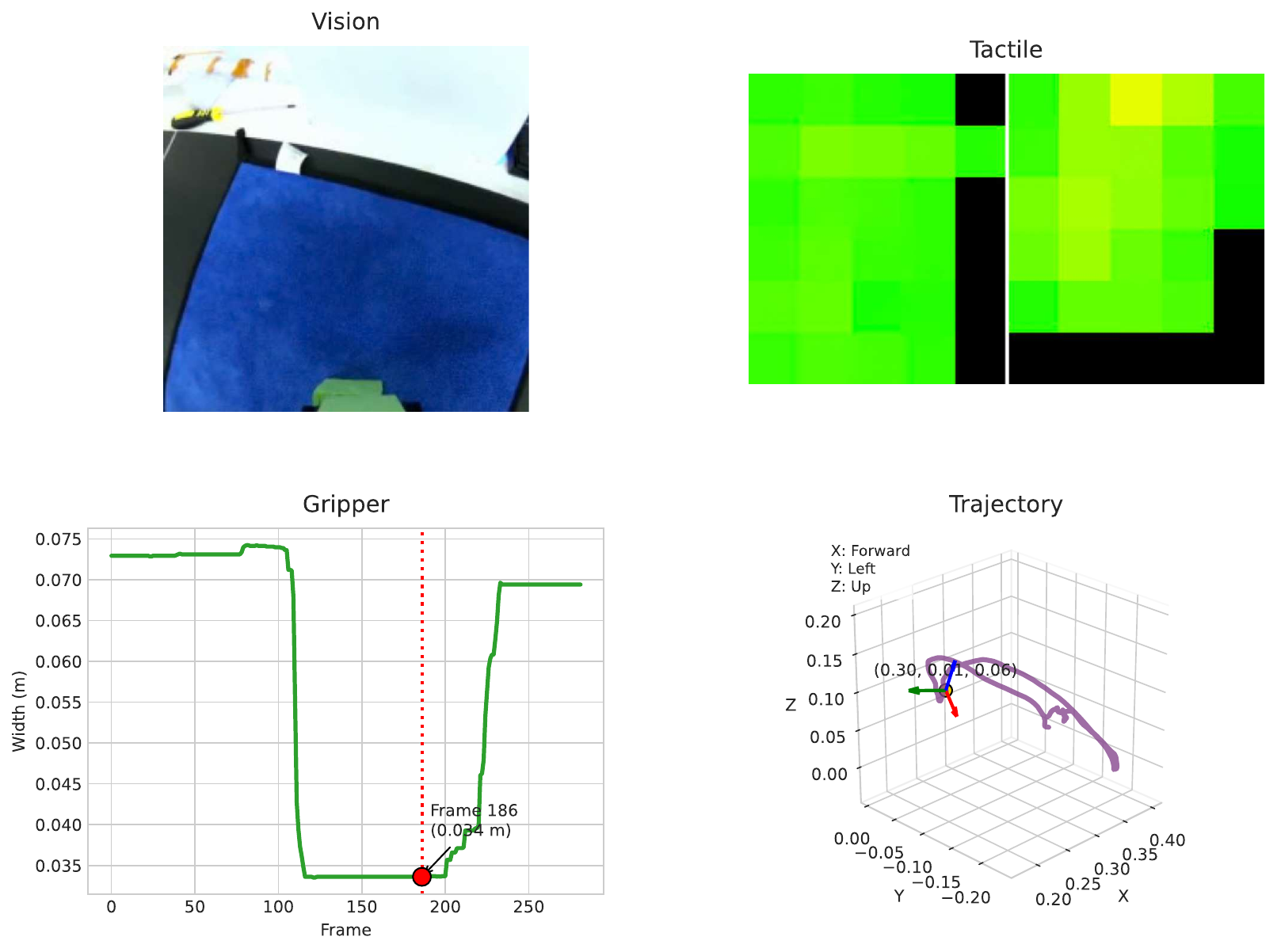}
\caption{Stack soft cubes}
\end{subfigure}
\caption{Representative synchronized demonstrations across six contact-rich tasks: wrist RGB and tactile observations are shown with gripper width and TCP motion.}
\label{fig:data_new}
\end{figure*}

We collect 201 demonstrations per task at 30~Hz on two platforms: PiPER (6-DoF) for toy-duck pick-and-place, parcel reversing, optical-module insertion, and hard-cube stacking; NERO (7-DoF) for soft-cube stacking, plugging in, and food scooping. We visualize synchronized multimodal  demonstrations across later six contact-rich tasks in Fig.~\ref{fig:data_new}. Subsampling every third frame gives 10~Hz control. 
Table~\ref{tab:task_summary} reports seven-task collection and deployment; Table~\ref{tab:key_ablations} separately tests ACTE components on soft-cube stacking. Multi-task coverage and single-task component evidence are therefore distinguished.

\begin{table*}[t]
\centering
\caption{Data collection efficiency and task success rates evaluated using our proposed algorithm (20 trials per evaluated entry). The results document deployment coverage and collection throughput. The mean success rate is averaged over all seven tasks.}
\label{tab:task_summary}
\small
\setlength{\tabcolsep}{5.5pt}
\begin{tabular}{lccc}
\toprule
\textbf{Task} & \textbf{Demos} & \textbf{Minutes} & \makecell{\textbf{Success rate}\\\textbf{(\%)}}\\
\midrule
Pick and place toy duck & 201 & 66 & \textbf{80}\\
Reverse parcel & 201 & 90 & \textbf{90}\\
Insert optical module & 201 & 76 & \textbf{80}\\
Stack hard cubes & 201 & 68 & \textbf{70}\\
Stack soft cubes & 201 & 46 & \textbf{90}\\
Plug in module & 201 & 46 & \textbf{70}\\
Scoop food & 201 & 87 & \textbf{80}\\
\midrule
Total / seven-task mean & 1407 & 479 & \textbf{80}\\
\bottomrule
\end{tabular}
\end{table*}

\begin{figure*}[t]
\centering
\includegraphics[height=5cm]{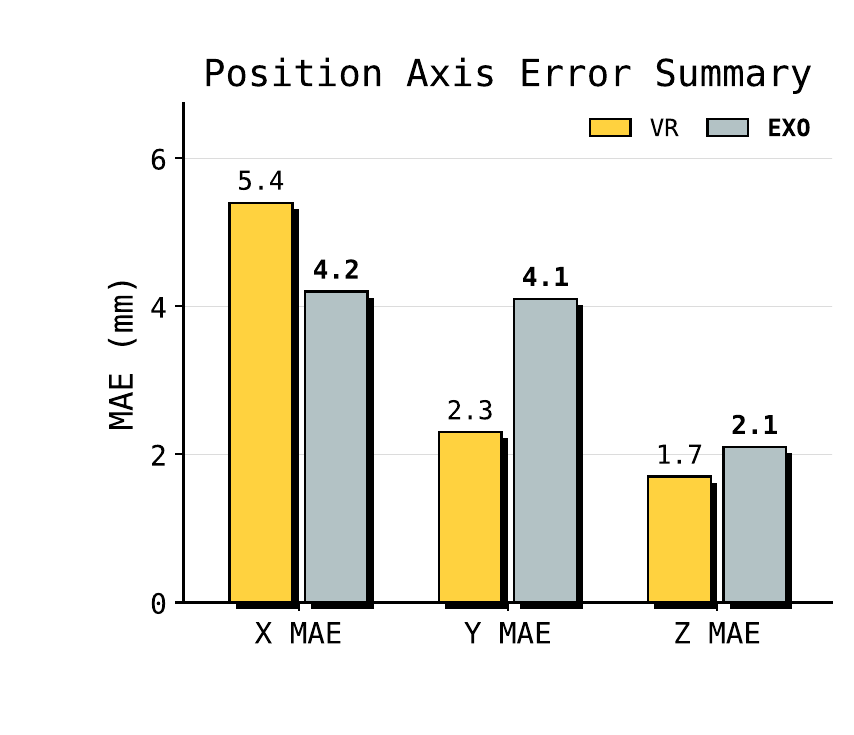}\hspace{0.02\textwidth}
\includegraphics[height=5cm]{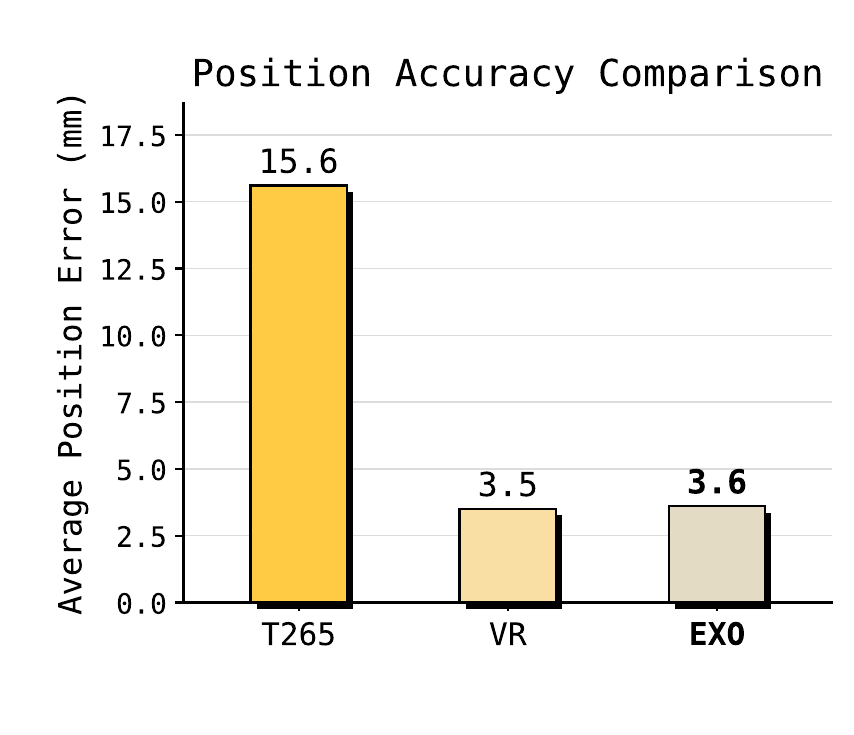}
\caption{Axis-wise MAEs (left); root-mean-square of axis MAEs for EXO and VR~\cite{xu2025exumi}, and mean reported T265 error~\cite{zhaxizhuoma2025fastumi} (right). Protocols and aggregation definitions differ; the values do not provide a matched accuracy ranking.}
\label{fig:summary_bar_new}
\end{figure*}

\begin{figure*}[t]
\centering
\begin{subfigure}[b]{0.42\textwidth}
\includegraphics[width=\linewidth,keepaspectratio]{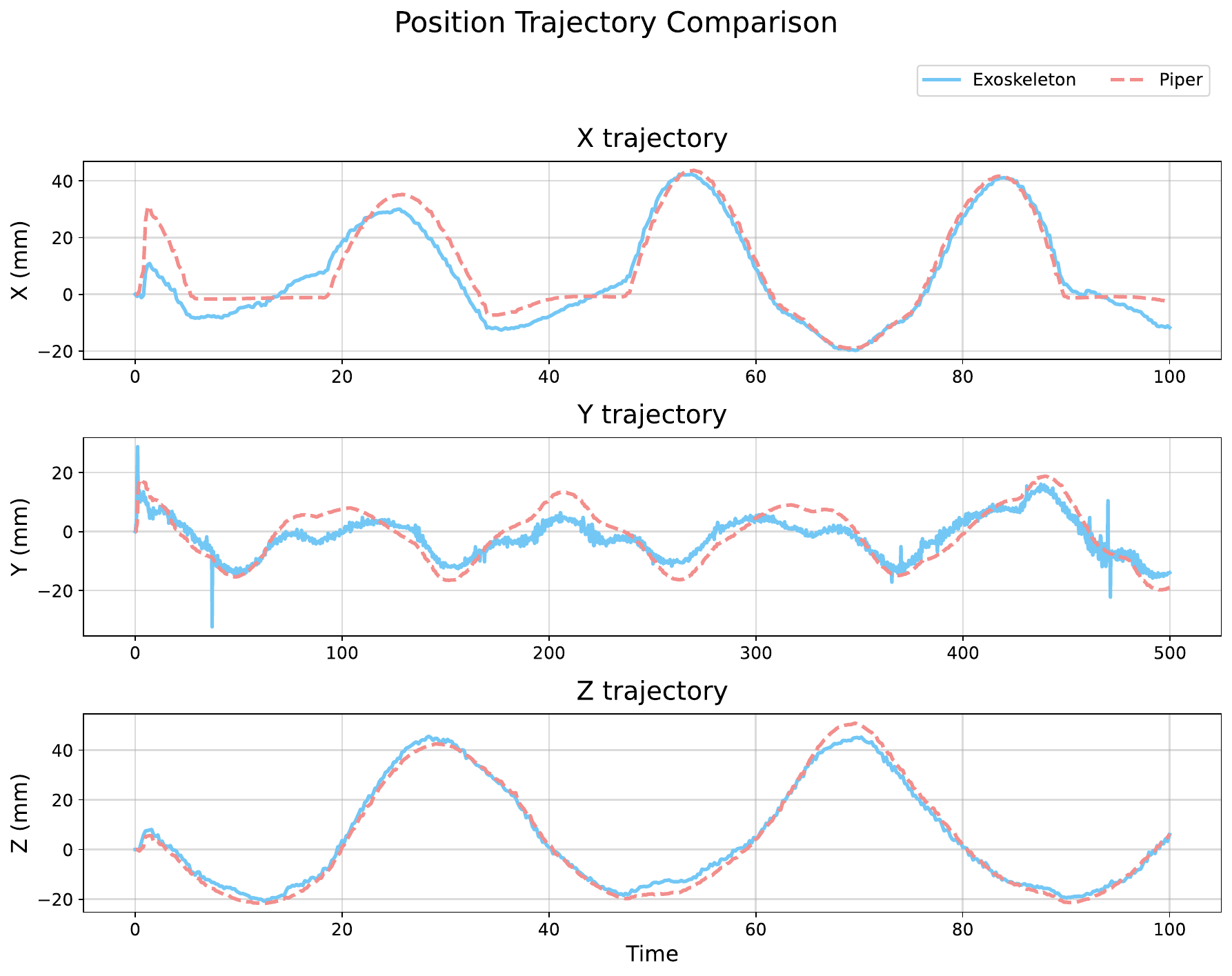}
\caption{Position}
\end{subfigure}\hfill
\begin{subfigure}[b]{0.42\textwidth}
\includegraphics[width=\linewidth,keepaspectratio]{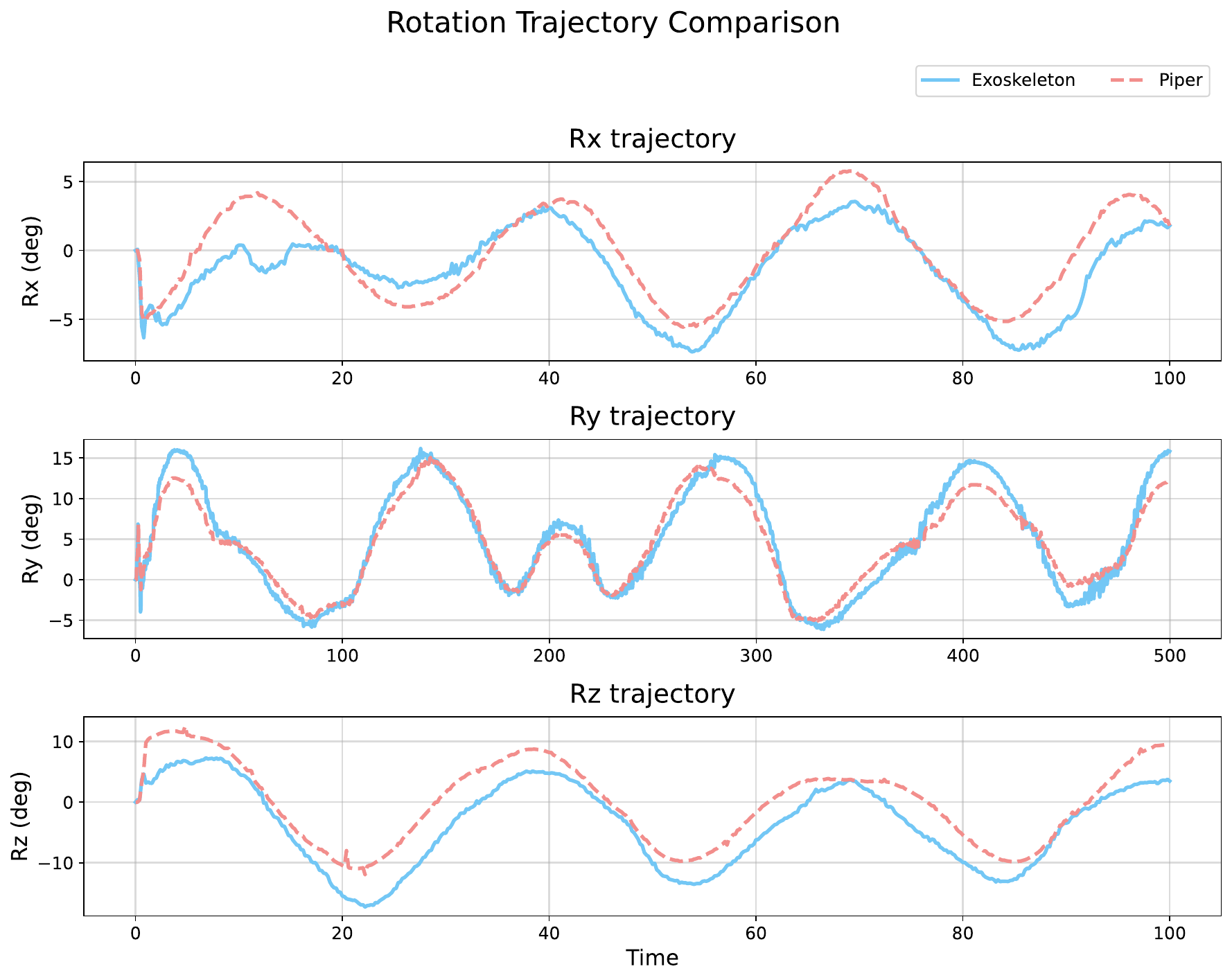}
\caption{Rotation}
\end{subfigure}
\caption{Exo-UMI versus PiPER reference trajectories, expressed relative to each initial TCP after endpoint-offset compensation.}
\label{fig:compare_curves_new}
\end{figure*}

We instantiate the $\pi_{0.5}$ tactile expert on the soft-cube stacking task with seed 42. The model uses $224\times224$ images, a two-frame history, 50-step chunks, bfloat16 arithmetic, and ten flow-matching steps. We reserve 5\% of episodes for validation. The measured camera latency is 96~ms. At 10~Hz, each action comprises relative translation, a 6D rotation representation, and gripper width.

Both stages run for 30k steps on two RTX~4090 GPUs with a 2k-step warm-up. Stage~1 uses a global batch size of 12, rank-16 VLM LoRA with a learning rate of $10^{-5}$, and full Action Expert fine-tuning at $5\times10^{-5}$. Stage~2 uses a global batch size of 16 and trains the new modules at $10^{-4}$. Both stages use AdamW, unit gradient clipping, and a constant post-warm-up learning-rate schedule. The foresight encoder and residual decoder each have three transformer layers and eight attention heads. The full model initializes the tactile encoder through reconstruction pretraining; the corresponding ablation learns the same encoder from a random initialization under otherwise identical settings.

\subsection{ACTE evaluation}
Table~\ref{tab:key_ablations} tests measured touch, foresight, and encoder pretraining on soft-cube stacking; Table~\ref{tab:task_summary} separately reports cross-regime deployment.

To compare the foresight pathway with direct tactile feedback, we construct a residual
baseline that receives the base action chunk and current measured tactile
latent but does not predict future tactile observations:
\begin{equation}
(\widehat{\mathbf A}_t,\mathbf Z_t)\rightarrow\Delta\mathbf A_t.
\label{eq:direct_tactile_residual}
\end{equation}
The direct-feedback baseline shares ACTE's tactile encoder, residual-decoder capacity, data, action-noise augmentation, and residual bounds. Removing foresight also removes predicted touch and discrepancy and changes action-memory inputs and total capacity. Thus, the comparison evaluates the complete foresight pathway rather than discrepancy alone.

\begin{table}[t]
\centering
\caption{Focused ablations for soft-cube stacking task. Each variant receives 20 trials.}
\label{tab:key_ablations}
\small
\setlength{\tabcolsep}{3.2pt}
\begin{tabular}{lcccc}
\toprule
\textbf{Variant} & \makecell{\textbf{Measured}\\\textbf{touch}} & \textbf{Foresight} & \makecell{\textbf{Encoder}\\\textbf{pretrain}} & \textbf{SR}\\
\midrule
No tactile & -- & -- & -- & 65\%\\
No tactile foresight & $\checkmark$ & -- & $\checkmark$ & 75\%\\
No encoder pretraining & $\checkmark$ & $\checkmark$ & -- & 85\%\\
Full ACTE & $\checkmark$ & $\checkmark$ & $\checkmark$ & \textbf{90\%}\\
\bottomrule
\end{tabular}
\end{table}

All variants share the Stage~1 checkpoint, data split, deployment constraints, and 20 initial conditions evaluated in randomized blocks. Full stacking completion defines success; memory selection, checkpoints, and stopping rules are fixed beforehand. No-tactile evaluates the frozen base policy without Stage~2. The three tactile variants share the Stage~2 budget and action noise; no-pretraining changes only the tactile encoder's initialization.

Full ACTE achieves 18/20 successes versus 13/20 without touch, 15/20 without foresight, and 17/20 without pretraining. These non-additive gains support the complete tactile pathway. The pretraining difference is one success.

\subsection{Exo-UMI Sensing and Collection Results}
Within a 30~cm workspace, PiPER executes sinusoidal motions while its SDK TCP feedback provides reference ground truth. The test compensates the 172~mm endpoint-to-TCP offset using PiPER orientation and expresses each stream relative to its initial TCP. After timestamp alignment, sample errors are $e_{i,k}=p^{\mathrm{exo}}_{i,k}-p^{\mathrm{PiPER}}_{i,k}$, with axis MAE $m_k=N_k^{-1}\sum_i|e_{i,k}|$. The plotting script uses 501 samples from one run for $x/z$ and 2500 from another for $y$, yielding 4.2/4.1/2.1~mm. The cross-run axis-MAE RMS is $\sqrt{(m_x^2+m_y^2+m_z^2)/3}\approx3.6$~mm; it is neither mean Euclidean distance nor sample-wise RMSE of a common 3D trajectory. Because offset compensation uses reference orientation, this test evaluates relative-motion consistency under that compensation, not independent absolute localization. Fig.~\ref{fig:compare_curves_new} shows the reference-relative trajectories. Collection totals are 1407 demonstrations in 479 minutes (46--90 per task), with 70--90\% deployment success and an 80\% mean (Table~\ref{tab:task_summary}); timing does not establish comparative collection efficiency.

\subsection{Action-Memory Layer Selection}
The held-out tactile-prediction criterion selects layer~4: MSE 0.327 versus 1.135 for final layer~17 (Table~\ref{tab:probe}). Closed-loop ranking of memory layers is outside this probe's scope.

\begin{table}[t]
\centering
\caption{Future-tactile probe MSE by Action Expert layer (lower is better). Layer indices are zero-based after the shared input layer.}
\label{tab:probe}
\small
\setlength{\tabcolsep}{2.6pt}
\begin{tabular}{lccccccc}
\toprule
Layer & \textbf{4} & 6 & 8 & 11 & 13 & 15 & 17\\
\midrule
MSE & \textbf{0.327} & 0.342 & 0.378 & 0.496 & 0.570 & 0.634 & 1.135\\
\bottomrule
\end{tabular}
\end{table}

\subsection{Tactile Representation Learning}
We evaluate tactile encoder adaptations on soft-cube stacking with the Stage~2 policy, demonstrations, and optimization budget fixed. Our three-layer CNN reconstructs TCCI magnitude, change, and occupancy. T-Dex-style~\cite{guzey2023dexterity} adapts a CNN; PercepSkin-style~\cite{sharma2025selfsupervised} adapts a four-layer transformer with spatial taxel tokens. Both reconstruct fixed-scale RGB heatmaps of the magnitude channel using the shared pretraining code; these are architecture adaptations, not reproductions of the original self-distillation objectives. All supply eight 256-dimensional tokens. Success denotes full-task completion; completion rate averages the fraction of task stages completed.

\begin{table}[t]
\centering
\caption{Adapted representation--encoder pipeline comparison (\%).}
\label{tab:tactile_pretraining}
\small
\setlength{\tabcolsep}{7pt}
\begin{tabular}{lccc}
\toprule
Metric & \textbf{Ours} & T-Dex-style & PercepSkin-style \\
\midrule
Success rate & \textbf{90.0} & 80.0 & 85.0 \\
Completion rate & \textbf{95.0} & 88.0 & 90.0 \\
\bottomrule
\end{tabular}
\end{table}

Our pipeline reaches 90\% success and 95\% completion versus 80/88\% and 85/90\% for the two adaptations. Input channels and encoder architectures both differ, so these results compare combined pipelines rather than isolate TCCI channels or rank the original methods. Table~\ref{tab:key_ablations} instead compares initialization of the same encoder.

\section{DISCUSSION}
ACTE's evaluated contribution is the complete plan-conditioned prediction and bounded-correction pathway. Immutable submitted actions complement robot collision and workspace checks. Evidence remains scoped to seven-task system deployment and stacking component comparisons with one backbone and training seed; the observed gains do not establish stability across seeds or tasks. Synthetic plan perturbations provide no physical slip-recovery evidence. The commercial single-arm exoskeleton limits cost and reach. Unseen-object generalization, broader embodiment transfer, and bimanual collection remain open.

\section{CONCLUSION}
Exo-UMI integrates exoskeleton tracking and synchronized multimodal collection, recording 1407 demonstrations in 479 minutes with 80\% mean deployment success across seven tasks. TCCI supplies explicit contact channels; the evaluated tactile pipeline combines this representation with its encoder. ACTE adds plan-conditioned prediction and bounded correction around a Stage~2-frozen planner. On soft-cube stacking, full ACTE reaches 90\% versus 65\% without touch, 75\% with direct correction, and 85\% without pretraining. Multi-task results establish deployment coverage; controlled stacking comparisons support tactile-pathway gains and a smaller observed initialization benefit.

\bibliographystyle{IEEEtran}
\linespread{0.94}
\bibliography{refs}

\end{document}